\documentclass[sigconf]{acmart}

\usepackage{multirow}

\usepackage{array}
\definecolor{UIHAction}{HTML}{166534}
\definecolor{UIHTime}{HTML}{1D4ED8}
\definecolor{UIHMedia}{HTML}{9F1239}
\definecolor{UIHCode}{HTML}{6D28D9}
\definecolor{UIHBoundary}{HTML}{52525B}
\newcommand{\UIHtoken}[2]{{\setlength{\fboxsep}{0.4pt}\colorbox{#1!8}{\textcolor{#1}{\ttfamily #2}}}\allowbreak}
\newcommand{\UIHaction}[1]{\UIHtoken{UIHAction}{<#1>}}
\newcommand{\UIHmark}[1]{\UIHtoken{UIHBoundary}{<#1>}}
\newcommand{\UIHgap}{\UIHtoken{UIHTime}{<|gap\_1m\_5m|>}}
\newcommand{\UIHrec}{\UIHtoken{UIHTime}{<RECTOKEN\_2h>}}
\newcommand{\UIHrecmedia}{\UIHtoken{UIHTime}{<RECTOKEN\_2h\textcolor{UIHMedia}{\_video}>}}
\newcommand{\UIHmedia}{\UIHtoken{UIHMedia}{<video>}}
\newcommand{\UIHcodes}{\UIHtoken{UIHCode}{<|sid\_1\_3|>..<|sid\_4\_7|>}}
\newcommand{\UIHentry}[1]{{\fontsize{6}{7.2}\selectfont #1}}
\newcolumntype{U}[1]{>{\raggedright\arraybackslash}p{#1}}
\AtBeginDocument{%
  }
\setcopyright{acmlicensed}
\copyrightyear{2018}
\acmYear{2027}
\acmDOI{XXXXXXX.XXXXXXX}
\acmConference[WSDM '27]{Decision Making for Modern Information
Retrieval System }{February 15--19,
  2027}{Hongkong}
\acmISBN{978-1-4503-XXXX-X/2018/06}

\begin{document}

\title[Structure Before Scale?]{Structure Before Scale? Exploratory Evidence on Formatting User Interaction Histories for LLM-based Generative Retrieval}

\author{Shubhanshu Mishra, Sourabh Kulkarni, Wenhan Gao, Wenjun Zhao, Alvin Chen, Jiarui Feng, Xiyuan Wang, Wenyu Wang, Luoshu Wang, Yao Wu, Zheng Wu, Nazanin Khosravani, Li Yu, Ke Pan, Haomin Yu, Chenglin Wei, Tao Jia, Dongqi Fu, Jerry Fu, Sri Reddy, Hong Li}
\affiliation{
\institution{Meta}
\city{Menlo Park, CA}
\country{US}
}

\renewcommand{\shortauthors}{Mishra et al.}

\begin{abstract}
Large language models (LLMs) can be adapted to recommendation by fine-tuning directly on user interaction histories (UIHs), yet UIH serialization is usually treated as incidental. On Feed Recommendations, keeping the model, semantic IDs (SIDs), and training recipe fixed and changing only the UIH format lifts exact Recall@400 by up to 69.6\% on photo and 32.7\% on video posts. Five takeaways emerge: recency tokens help; media type is the largest single improvement; tagging every action gives the best semantic recall at slightly lower exact video recall; removing apparently weak events hurts; and longer or broader histories add little. In a matched comparison, supervising only new interactions further improves exact Recall@400 by 34.3\%. These results motivate a \emph{structure-before-scale} hypothesis: fix what the model sees before scaling what it sees.
\end{abstract}


\maketitle

\noindent \textbf{Organization Portrait}: Meta builds technologies that help people connect with friends and family, find communities, and grow their businesses, operating a family of apps used by around 3.6 billion people each day. Meta develops the systems that deliver personalized recommendations across its platforms, helping people discover the content, products, and communities relevant to them.

\noindent \textbf{Presenter Biography}: Shubhanshu Mishra is a Staff ML Engineer at Meta Recommendation Systems, building large-scale ranking models and applying LLMs to recommendations. He has previously led work on search, recsys, graph modeling, and content understanding at Doordash, Instacart, and Twitter. His research combines content and social graph signals for NLP and recommendations, following a PhD at the University of Illinois on information extraction from social content. His work appears in US patents and venues including NeurIPS, EMNLP, CSCW, and PLoS One.

\vspace{-6pt}
\section{Introduction}
Generative recommenders predict items as discrete SIDs~\cite{rajput2023tiger,singh2023semantic}, and continued pretraining treats user behavior as a language-like corpus~\cite{ma2025cprec}, often mixed with SID-text grounding data, with smooth data-scaling laws~\cite{zhang2026scaling}. We instead study UIH fine-tuning: a pretrained LLM is trained directly on serialized UIHs without a separate SID-grounding stage, which has given only incremental improvements in our setting. A UIH, however, is not a sentence: it carries item identity, action, time, and modality, and the same events can be serialized into very different learning problems. Generic delimiters hide recency, long histories add heterogeneity~\cite{lin2023rella}, and LLM recommenders may underuse event order~\cite{kim2025lost}. For Feed Recommendations, we ask: before scaling data or history length, how much does UIH \emph{structure} matter? Table~\ref{tab:formats} groups our variants by the lever they change, and each group maps to one takeaway in Section~\ref{sec:takeaways}.

\begin{table*}[t]
  \caption{UIH variants grouped by the lever they change, with relative Recall@400 lift over Legacy RecToken (exact: full-depth SID match; soft: 99.99 similarity threshold; unweighted means over each media type's events). T1--T5 match Section~\ref{sec:takeaways}.}
  \label{tab:formats}
  \vspace{-8pt}
  \centering
  \scriptsize
  \setlength{\tabcolsep}{1.5pt}
  \begin{tabular*}{\textwidth}{@{\extracolsep{\fill}}U{0.09\textwidth}U{0.345\textwidth}U{0.16\textwidth}rrrrU{0.165\textwidth}@{}}
    \toprule
    & & & \multicolumn{2}{c}{Exact SID lift} & \multicolumn{2}{c}{Soft@99.99 lift} & \\
    \cmidrule(lr){4-5}\cmidrule(lr){6-7}
    Report column & Example UIH entry & Change & Photo & Video & Photo & Video & Takeaway \\
    \midrule
    Legacy RecToken & \UIHentry{\UIHaction{like}\UIHmark{RECTOKEN}\UIHcodes\UIHmark{/RECTOKEN}} & Baseline. & 0.0\% & 0.0\% & 0.0\% & 0.0\% & Reference format. \\
    \midrule
    Time Rec & \UIHentry{\UIHaction{like}\UIHrec\UIHcodes} & Recency tag; $\sim$160 events. & +16.0\% & +8.1\% & +2.0\% & -0.3\% & \multirow{2}{=}{\textbf{T1 Recency:} exposing time lifts exact recall on both media.} \\
    Elapsed Gap & \UIHentry{\UIHaction{like}\UIHgap\UIHmark{RECTOKEN}\UIHcodes\UIHmark{/RECTOKEN}} & Inter-event gap; $\sim$160 events. & +16.7\% & +8.5\% & +4.0\% & +0.1\% & \\
    \midrule
    Full, no media & \UIHentry{\UIHaction{like}\UIHrec\UIHcodes} & Time Rec with 250 events. & +10.3\% & +5.3\% & +2.4\% & +0.1\% & \multirow{2}{=}{\textbf{T2 Media type:} largest single improvement on the same history.} \\
    Full + media & \UIHentry{\UIHaction{like}\UIHrecmedia\UIHcodes} & Recency + media; 250 events. & +68.3\% & +32.7\% & +13.8\% & +9.7\% & \\
    \midrule
    Multi-Action & \UIHentry{\UIHgap\UIHmark{start\_of\_item}\UIHmedia\UIHcodes\UIHaction{like}\UIHaction{comment}\UIHmark{end\_of\_item}} & All actions + gap + media. & \textbf{+69.6\%} & +20.4\% & \textbf{+17.4\%} & \textbf{+10.0\%} & \textbf{T3 Actions:} best soft recall; lower video exact recall. \\
    \midrule
    Video Subsample & \UIHentry{\UIHaction{like}\UIHmark{RECTOKEN}\UIHcodes} & Drops 90\% of shallow watches. & -1.5\% & -16.5\% & -0.1\% & -3.0\% & \multirow{2}{=}{\textbf{T4 Event selection:} dropping weak events hurts video most.} \\
    Less Video & \UIHentry{\UIHaction{like}\UIHrecmedia\UIHcodes} & Tiered fill, deep-watch floor. & +40.3\% & -15.3\% & +12.9\% & +2.0\% & \\
    \midrule
    Long History & \UIHentry{\UIHaction{like}\UIHrecmedia\UIHcodes} & Per-recency-bucket quotas. & +64.4\% & +29.8\% & +14.3\% & +9.5\% & \textbf{T5 History coverage:} roughly neutral vs.\ Full + media. \\
    \bottomrule
  \end{tabular*}
  \par\vspace{2pt}
  \noindent\parbox{\textwidth}{\scriptsize
    Examples: one video item, SID $(3,4,5,7)$ (middle elided), liked and commented, 90 min before cutoff, 3 min after the prior item; single-action rows keep \texttt{<like>}. Colors: \textcolor{UIHAction}{action}, \textcolor{UIHTime}{time}, \textcolor{UIHMedia}{media}, \textcolor{UIHCode}{SID}, \textcolor{UIHBoundary}{boundary}.
  }
  \vspace{-12pt}
\end{table*}

\vspace{-6pt}
\section{Setup}
All variants share the same four-token hierarchical SID, an approximately one-billion-parameter decoder, and the same UIH fine-tuning recipe on packed histories, starting from the pretrained LLM without SID grounding; they change only the grammar around each item, the event metadata, or which events are kept. The legacy format keeps roughly 160 events per user and the full formats cap histories at 250. Every model is evaluated after one full training epoch. For each media type, the model generates 400 items by constrained decoding over a trie of that media type's candidate pool; we score them against future interactions of 79,816 photo and 79,648 video viewers on photo events (like, click, sparse, skip, and dwell-time thresholds) and video events (like, view-time thresholds, and long-video watch-time thresholds). We report exact full-depth SID Recall@400 and Soft@99.99 Recall@400, which also accepts candidates above the top-0.01\% item-pair similarity cutoff in SID space. Each event's recall is macro-averaged over viewers; Table~\ref{tab:formats} takes unweighted means over the events of each media type and computes lift on those means, not per event. All numbers are single-run point estimates.

\vspace{-6pt}
\section{Takeaways}\label{sec:takeaways}
\textbf{T1: Exposing time helps, however it is encoded.} Legacy RecToken shows which items a user engaged with, not when. Feed engagement skews toward recent items, and staleness is a problem for social-media feeds, so the model needs to know how old each interaction is. Tagging each item with one of seven age buckets relative to the training cutoff in a self-delimiting token (Time Rec), or adding one of eight gap buckets since the previous event to the legacy grammar (Elapsed Gap), lifts exact recall by 16--17\% on photo and 8--9\% on video. Soft recall improvements are at most 4.0\%, so recency mainly helps pick the exact item.

\textbf{T2: Media type is the largest single lever.} Media type turns unconditional generation into conditional generation, where each media type is retrieved separately, and lets the model learn from a multi-modal history that gives a better user prior. On the same 250-event history, adding media type (\texttt{<RECTOKEN\_2h\_video>}) moves exact lift from +10.3\% to +68.3\% on photo and from +5.3\% to +32.7\% on video; macro exact Recall@400 rises from 21.25\% to 28.89\% and Soft@99.99 from 64.44\% to 71.09\%. The improvement holds on every event under both metrics.

\textbf{T3: More action tags trade exact video recall for semantic recall.} Multi-Action emits every action a user took on a post. A dominant action such as like does not always capture finer interest such as dwell and click, which matter more for retrieval; since the dominant action is hard to predict, these finer actions add signal, akin to multi-task learning in recommendation models. Against its parent Full + media, it reaches parity on photo exact recall (+0.18 pp absolute) and has the highest soft lift on both media (+17.4\% and +10.0\%), reaching 72.33\% macro soft recall, with the best soft recall on every event except like. On video, however, exact lift falls from +32.7\% to +20.4\%, trailing on every video event; the deficit concentrates on like, which loses 6.46 pp versus at most 3.93 pp elsewhere.

\textbf{T4: Removing apparently weak events hurts.} Video Subsample skips 90\% of shallow watches, leaving them under 3\% of emitted items versus 52.5\% for deep watches, and falls below Legacy RecToken on every column and on exact recall for every event, though it also uses a longer 250-event history. Less Video fills the Full + media sequence length by value tier with a deep-watch floor, cutting video's share of the history from 82.4\% to 69.6\% (it also adds two watch-depth action tokens); this turns video exact lift from +32.7\% to -15.3\%, cuts photo from +68.3\% to +40.3\%, and trails Full + media on every event. As with multi-action, dropping events makes the UIH discontinuous and sparse, losing signal that shallow watches still carry.

\textbf{T5: More history adds little.} Raising the Time Rec cap from about 160 to 250 events lowers exact lift (+16.0\% to +10.3\% on photo, +8.1\% to +5.3\% on video) and exact recall on every event, yet raises soft recall on every event. Per-recency-bucket quotas (Long History) stay within four points of Full + media on every column and fall below it on exact recall for all but one event. Longer histories grow backward in time, making the most recent events harder to learn, though the added context still helps semantic similarity as measured by soft recall.

\vspace{-6pt}
\section{Beyond Format: Focused Supervision}
Full-token causal loss on packed histories spends most of its gradient re-predicting old interactions. With histories, order, initialization, and compute fixed, restricting the UIH fine-tuning loss to new interactions instead of full replay raises exact Recall@400 from 15.45\% to 20.75\% (+34.30\%) and Soft@99.99 from 61.89\% to 64.46\%.

\vspace{-8pt}
\bibliographystyle{ACM-Reference-Format}
\bibliography{references}


\end{document}